\documentclass{article}

\usepackage{microtype}
\usepackage{graphicx}
\usepackage{subcaption}
\usepackage{booktabs} 

\usepackage{multirow}

\usepackage{hyperref}

\usepackage[preprint]{icml2026}

\makeatletter
\ifdefined\isaccepted\else
  \renewcommand{\printAffiliationsAndNotice}[1]{}
  \icmlsetsymbol{@anon}{}  
  \ifdefined\icml@noticeprintedtrue
    \icml@noticeprintedtrue
  \fi
\fi
\makeatother

\usepackage{amsmath}
\usepackage{amssymb}
\usepackage{mathtools}
\usepackage{amsthm}
\usepackage{enumitem}

\usepackage[capitalize,noabbrev]{cleveref}

\usepackage{etoolbox}
\AtBeginEnvironment{figure}{\pdfrunninglinkoff}
\AtEndEnvironment{figure}{\pdfrunninglinkon}
\AtBeginEnvironment{figure*}{\pdfrunninglinkoff}
\AtEndEnvironment{figure*}{\pdfrunninglinkon}
\AtBeginEnvironment{table}{\pdfrunninglinkoff}
\AtEndEnvironment{table}{\pdfrunninglinkon}
\AtBeginEnvironment{table*}{\pdfrunninglinkoff}
\AtEndEnvironment{table*}{\pdfrunninglinkon}

\theoremstyle{plain}

\theoremstyle{definition}

\theoremstyle{remark}

\usepackage[textsize=tiny]{todonotes}

\newif\ifshowcomments
\showcommentstrue
\newcommand{\newcollaborator}[3]{%
  \expandafter\DeclareRobustCommand\csname #1\endcsname[1]{%
    \ifshowcomments\textcolor{#3}{[#2: ##1]}\fi}}
\newcollaborator{alice}{Alice}{red}
\newcollaborator{bob}{Bob}{blue}
\newcollaborator{carol}{Carol}{teal}
\newcollaborator{dave}{Dave}{orange}
\newcollaborator{erin}{Erin}{violet}
\newcollaborator{frank}{Frank}{magenta}

\icmltitlerunning{cd1: Reinforcing Causal Diffusion Language Models}

\begin{document}

\twocolumn[
  \icmltitle{cd1: Reinforcing Causal Diffusion Language Models with Exact Likelihood Policy Optimization over Contiguous Parallel Decoding}



  \icmlsetsymbol{equal}{*}

  \ifdefined\ispreprint
  {\centering
    {\bf Qi~He, Yiyang~Fang, Minghao~Liu, Guanyu~Jiang, Zhennan~Shen, James~Kwok, Yi~R.~Fung}\\
    The Hong Kong University of Science and Technology\\
    {\ttfamily qheam@cse.ust.hk, yrfung@ust.hk}\par}
  \else
  \begin{icmlauthorlist}
    \icmlauthor{Qi He}{hkust}
    \icmlauthor{Yiyang Fang}{hkust}
    \icmlauthor{Minghao Liu}{hkust}
    \icmlauthor{Guanyu Jiang}{hkust}
    \icmlauthor{Zhennan Shen}{hkust}
    \icmlauthor{James Kwok}{hkust}
    \icmlauthor{Yi R. Fung}{hkust}
  \end{icmlauthorlist}

  \icmlaffiliation{hkust}{The Hong Kong University of Science and Technology, Hong Kong}

  \icmlcorrespondingauthor{Qi He}{qheam@cse.ust.hk}
  \icmlcorrespondingauthor{Yi R. Fung}{yrfung@ust.hk}
  \fi

  \icmlkeywords{Machine Learning, ICML}

  \vskip 0.3in
]



\printAffiliationsAndNotice{}  

\begin{abstract}
  Causal diffusion language models (DLMs) combine the parallel decoding of diffusion with the tractability of autoregressive models. However, existing practice largely inherits its decoding order and reinforcement learning (RL) objective from bidirectional DLMs, leaving principles specific to the causal setting underexplored. We show that the confidence-based arbitrary order adopted from bidirectional DLMs is harmful, as it lets the model commit \emph{leap} tokens before the context on their left is decided, and it lowers accuracy, exploration capability and decoding speed at inference. Decoding in the sequential order, in which every pass commits a contiguous run of tokens, removes leap tokens while keeping parallel commits and raises average code accuracy from 53.7\% to 63.9\%. We further show that under this \emph{contiguous parallel decoding} the likelihood of a decoding trajectory can be computed exactly in a single forward pass, and propose \emph{Exact Likelihood Policy Optimization} (ELPO), which optimizes the parallel decoding policy that is executed at inference. ELPO outperforms all baselines on math and code benchmarks across different backbones, exceeding the strongest baseline by up to 13.4 points in average accuracy, and it remains the most accurate method when all methods are decoded at the same speed. Together, contiguous parallel decoding and ELPO form cd1, a unified framework for decoding and reinforcing causal DLMs.
  \ificmlshowauthors Our code is publicly available.\footnote{\url{https://github.com/H0key-22/cd1}}\fi
\end{abstract}

\section{Introduction}

\begin{figure}[t]
    \centering
    \includegraphics[width=\columnwidth]{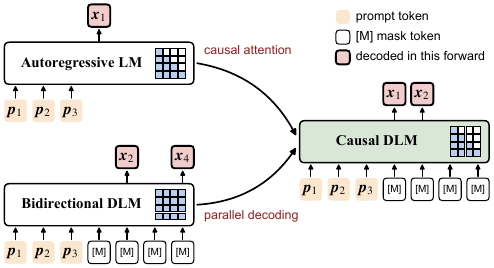}
    \caption{One forward pass of three model families after the same prompt. An autoregressive LM uses causal attention and decodes one token. A bidirectional DLM takes [M] inputs and decodes several tokens at arbitrary positions. A causal DLM keeps causal attention and decodes several tokens in parallel. The grid in each block is its attention mask, with queries as rows, keys as columns and allowed attention as filled cells.}
    \label{fig:model-comparison}
\end{figure}

Diffusion language models (DLMs) generate text by iteratively unmasking tokens~\citep{austin2021structured,lou2024discrete,sahoo2024simple,shi2024simplified,ou2024absorbing} and can commit several tokens in one forward pass. Like earlier non-autoregressive models~\citep{gu2018non,ghazvininejad2019mask}, they offer a route to faster generation than autoregressive decoding~\citep{deschenaux2024beyond,israel2025accelerating}. They have since been scaled to general-purpose language models such as LLaDA~\citep{nie2025large} and Dream~\citep{ye2025dream}, specialized for code~\citep{gong2025diffucoder,xie2025dream}, and deployed in commercial systems~\citep{khanna2025mercury,googledeepminddiffusion2025,song2025seed}. In practice, however, this speed advantage is limited by bidirectional attention, under which the hidden states of decoded tokens change at every step, so key-value caching can only be approximated~\citep{wu2025fast,ma2025dkv}. Following earlier steps towards causal structure~\citep{arriola2025block,wu2025fastv2}, causal DLMs~\citep{wedlm2025} remove this limitation by performing parallel masked decoding under standard causal attention, which permits exact caching and direct deployment on existing inference engines~\citep{kwon2023efficient} (\cref{fig:model-comparison}). However, two key questions remain open for more systematic investigation: (1) \textbf{in which order} a causal DLM should commit its tokens, and (2) \textbf{how to optimize} its parallel decoding policy with reinforcement learning (RL). Existing causal DLMs retain the confidence-based arbitrary order designed for bidirectional models~\citep{chang2022maskgit,nie2025large,wu2025fast,kim2025train,peng2025path}, and existing RL methods for DLMs are likewise built around arbitrary-order decoding.

In this work, we first revisit the decoding order of causal DLMs. Under the arbitrary order, a token can be committed while a masked position on its left is still undecoded. We term such a token a \emph{leap} token. The value of a leap token is fixed before its left context is determined, although under causal attention it is ultimately encoded as a continuation of that context. Our analysis shows that leap tokens degrade causal DLMs at inference, without any training involved. Compared with decoding without leaps, the arbitrary order yields lower accuracy, lower pass@$k$ and fewer tokens per forward (TPF), and an ablation attributes most of the degradation to leaps taken when no position is confident. The remaining leaps are confident commits, but at the same decoding speed they still lower accuracy. This complements the recent analysis of bidirectional DLMs, which finds that arbitrary order narrows exploration and therefore samples RL rollouts autoregressively~\citep{ni2026flexibility}. In causal DLMs the order impairs accuracy and speed as well, and it can be corrected without giving up parallel commits. We adopt the \emph{sequential} order, in which every pass commits a contiguous run of tokens that extends the decoded prefix, and refer to the resulting procedure as \emph{contiguous parallel decoding}. It eliminates leap tokens while retaining parallel decoding capability. On the representative causal DLM WeDLM-7B-Base, contiguous parallel decoding improves average accuracy in the code domain from 53.7\% to 63.9\% and pass@16 from 66.6\% to 72.9\%, while raising TPF from 1.45 to 1.54 (\cref{tab:decoding_order}).

RL has become the standard approach for strengthening the reasoning of autoregressive models~\citep{shao2024deepseekmath,guo2025deepseek,yu2025dapo,qian2025toolrl,he2025veri}, yet it does not transfer directly to DLMs. Policy-gradient methods~\citep{williams1992simple,schulman2017proximal} require the likelihood of each rollout under the current policy, which is intractable for a DLM under an arbitrary unmasking order. Existing methods therefore substitute a one-step estimate~\citep{zhao2025d1}, a weighted surrogate~\citep{tang2025wd1}, an evidence lower bound~\citep{ou2025principled}, a trajectory-level approximation~\citep{wang2025revolutionizing} or a trajectory likelihood that requires a constrained sampler~\citep{wang2025d2}. Related efforts reduce the variance of such estimates or optimize the denoising chain directly~\citep{gong2025diffucoder,zhu2025llada,huang2025reinforcing,he2026reinforcement}. Consequently, no existing method exploits causal attention, which together with contiguous parallel decoding makes the likelihood of a decoding trajectory exactly and efficiently computable.

In the sequential order every committed token is preceded only by committed tokens, so under causal attention its hidden state remains fixed in all later passes. The likelihood of a parallel decoding trajectory therefore factorizes into terms that can be evaluated jointly. Appending one [M] per rollout token, with each [M] attending to exactly the context available when its position was decoded, recovers every term in a single forward pass. Building on this property, we propose \emph{Exact Likelihood Policy Optimization} (ELPO), which uses the exact likelihood of the parallel trajectory in the GRPO objective~\citep{shao2024deepseekmath}. ELPO thus trains the parallel decoding policy exactly as it is executed at inference, with the same gradient as replaying every decoding step and at the cost of a single forward pass per rollout. We refer to the combination of contiguous parallel decoding and ELPO as cd1, a framework that covers both how a causal DLM decodes and how it is reinforced.

We evaluate ELPO on WeDLM-7B-Base and WeDLM-8B-Base across math and code benchmarks, against d1, ESPO, TraceRL, d2 and GRPO applied to the autoregressive next-token decoding policy. ELPO achieves the highest average accuracy in all four settings. On WeDLM-8B code it reaches 57.6\%, compared with 40.1\% for the base model and 44.2\% for the strongest baseline (\cref{tab:rl_main}). Because RL alters the number of tokens committed per pass, we further compare all methods at 1, 2 and 3 tokens per forward (TPF). ELPO remains the most accurate method at every speed and preserves its gain under parallel decoding. At TPF 3 with the 7B model, autoregressive GRPO falls to the accuracy of the base model on math (13.6\% against 13.2\%, with 31.7\% for ELPO), and on code ELPO reaches 21.9\% while no other method exceeds 10.2\% (\cref{fig:tpf_acc}). These results suggest that optimizing the exact likelihood of the executed decoding policy is what lets the gains of RL carry over to parallel decoding rather than fade with speed.

In summary, our contributions are as follows.
\begin{itemize}
  \item We uncover that the arbitrary \textbf{decoding order of causal DLMs} degrades accuracy, exploration, and speed through two distinct failure modes, where high-entropy leaps drive bulk loss and low-entropy leaps lower accuracy at the same speed, both of which can be resolved cleanly through contiguous parallel decoding.
  \item We propose \textbf{ELPO}, a novel policy optimization method that computes the exact likelihood of a parallel decoding trajectory in a single forward pass, so that RL effectively optimizes the decoding policy used at inference.
  \item We show empirically that ELPO achieves the \textbf{highest average accuracy} among all methods on math and code for both causal DLM backbones, WeDLM-7B-Base and WeDLM-8B-Base, across every threshold and every decoding speed.
\end{itemize}

\section{Related Work}
\paragraph{Causal diffusion language models.}
\looseness=-1 Diffusion models~\citep{ho2020denoising} have been extended to text in continuous embedding space~\citep{li2022diffusion,gulrajani2023likelihood} and in discrete token space~\citep{hoogeboom2021argmax,austin2021structured,lou2024discrete}. Among them, masked diffusion~\citep{sahoo2024simple} has been scaled to large language models~\citep{nie2025large,ye2025dream}, code models~\citep{xie2025dream,gong2025diffucoder} and commercial systems~\citep{khanna2025mercury,googledeepminddiffusion2025,song2025seed}, and has been studied for its data efficiency~\citep{ni2025diffusion,prabhudesai2025diffusion} and for reasoning and planning~\citep{ye2024beyond,ye2024diffusion}. These models use bidirectional attention, so the hidden states of decoded tokens change at every denoising step and key-value caching can only be approximated~\citep{wu2025fast,ma2025dkv}. A recent line of work brings back causal structure, either by generating blocks autoregressively with diffusion inside each block~\citep{arriola2025block,wu2025fastv2}, or by running masked decoding under causal attention, defined over the denoising order~\citep{sahoo2025esoteric} or over token positions as in autoregressive models~\citep{wedlm2025}. We study the latter, which we refer to as causal DLMs.

\paragraph{Decoding order.}
\looseness=-1 Masked DLMs can decode in an arbitrary order, since their objective is equivalent to that of an any-order autoregressive model~\citep{hoogeboom2022autoregressive,ou2024absorbing,zheng2024masked}. In practice, positions are committed by prediction confidence~\citep{chang2022maskgit,nie2025large,ye2025dream,wu2025fast}, and the order can be planned or revised during sampling~\citep{liu2024think,peng2025path,wang2025remasking}. An adaptive order improves masked diffusion models~\citep{kim2025train}, but for bidirectional DLMs the arbitrary order has been argued to limit reasoning~\citep{ni2026flexibility}. Causal DLMs only bias the confidence-based selection toward left-to-right inside a sliding window~\citep{wedlm2025}, so a token can still be committed while positions on its left are masked. Multi-token prediction~\citep{gloeckle2024better} and speculative decoding~\citep{leviathan2023fast} in autoregressive models also produce several tokens per step, but they keep only a verified contiguous prefix and never change the order. We isolate this effect with leap and bypass tokens and show that strictly sequential commitment is better for causal DLMs.

\paragraph{Reinforcement learning for DLMs.}
Reinforcement learning has become a standard way to improve the reasoning of autoregressive language models~\citep{guo2025deepseek,yu2025dapo,qian2025toolrl,he2025veri}. The underlying policy-gradient methods, from REINFORCE~\citep{williams1992simple} to PPO~\citep{schulman2017proximal} and GRPO~\citep{shao2024deepseekmath}, need the likelihood of each rollout under the current policy. For DLMs this likelihood depends on the unmasking order and has so far been approximated, with one-step estimates~\citep{zhao2025d1}, weighted-likelihood objectives~\citep{tang2025wd1}, the ELBO as a sequence-level proxy~\citep{ou2025principled}, or optimization along the inference trajectory~\citep{wang2025revolutionizing}, or computed in one pass under a constrained any-order sampler~\citep{wang2025d2}. Related efforts apply reinforcement learning to the denoising chain~\citep{huang2025reinforcing,he2026reinforcement} or reduce the variance of the estimate~\citep{gong2025diffucoder,zhu2025llada}. Treating the DLM as an autoregressive model gives an exact likelihood, but of the autoregressive next-token decoding policy rather than of the parallel decoder. ELPO leaves the sampler unchanged, since under the sequential order causal attention already makes the likelihood of the parallel decoding trajectory exactly computable in a single forward pass. Its policy gradient therefore coincides with that of the decoding process executed at inference (\cref{app:step_grad}).

\section{Causal DLMs Favor Sequential Order}
\label{sec:analysis}
Causal DLMs adopt the confidence-based arbitrary order of bidirectional DLMs without modification. Before turning to RL, we show that this order degrades causal DLMs at inference and trace the loss to \emph{leap} tokens, which are committed while masked positions to their left remain undecided. We compare it with a sequential order on three metrics, namely mean accuracy for reasoning quality, pass@$k$ for the exploration capability of the sampled solutions, and tokens per forward (TPF) for decoding speed.  Prior analysis of bidirectional DLMs relates the arbitrary order to reduced exploration~\citep{ni2026flexibility}, whereas here we measure its effect on the accuracy and speed of causal DLMs at inference, and separate leap tokens by their entropy, which has been shown to be an important signal along the reasoning path~\citep{wang2026beyond}.

\begin{figure}[t]
    \centering
    \includegraphics[width=\columnwidth]{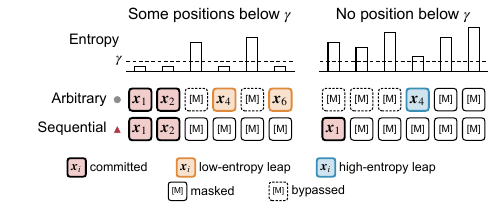}
    \caption{The two decoding orders commit different positions after the same forward pass (illustrative entropies). On the left, some positions are below the threshold $\gamma$, so the arbitrary order commits all of them, the sequential order only the leading run. On the right, no position is below $\gamma$, so the arbitrary order commits the lowest-entropy position, the sequential order the leftmost one. A leap token is committed while a mask to its left remains, and that mask is bypassed. Leaps are low-entropy (orange) when some position is below $\gamma$ and high-entropy (blue) otherwise. The same colors and markers are used in Figure~\ref{fig:leap-ablation}.}
    \label{fig:decoding-order}
\end{figure}

\begin{table}[t]
\centering
\caption{Sequential vs.\ arbitrary decoding order with the official evaluation prompts ($\gamma=0.2$, temperature 0.1). Acc is accuracy (\%, mean$\pm$std over 16 runs), P@16 is pass@16 (\%), and TPF is tokens per forward, lower-bounded at 1. The higher value of each pair is in bold.}
\label{tab:decoding_order}
\small
\setlength{\tabcolsep}{3pt}
\resizebox{\columnwidth}{!}{%
\begin{tabular}{@{}llcccccc@{}}
\toprule
 & & \multicolumn{3}{c}{Sequential} & \multicolumn{3}{c}{Arbitrary} \\
\cmidrule(lr){3-5} \cmidrule(l){6-8}
Model & Benchmark & Acc & P@16 & TPF & Acc & P@16 & TPF \\
\midrule
\multirow{7}{*}{\rotatebox[origin=c]{90}{WeDLM-7B}} & \multicolumn{7}{l}{\textit{Math \& Science}} \\
 & \quad GSM8K     & \textbf{86.9}{\scriptsize$\pm$0.9} & \textbf{95.7} & \textbf{1.85} & 84.9{\scriptsize$\pm$1.0}          & 93.8          & 1.83          \\
 & \quad MATH-500  & \textbf{46.0}{\scriptsize$\pm$1.6} & \textbf{67.6} & 2.16          & 42.2{\scriptsize$\pm$1.6}          & 67.2          & \textbf{2.28} \\
 & \quad GPQA-D    & \textbf{34.8}{\scriptsize$\pm$2.7} & \textbf{84.3} & \textbf{1.56} & 32.3{\scriptsize$\pm$2.4}          & 82.8          & 1.54          \\
\addlinespace[2pt]
 & \multicolumn{7}{l}{\textit{Code Generation}} \\
 & \quad MBPP      & \textbf{60.2}{\scriptsize$\pm$1.0} & \textbf{69.5} & \textbf{1.32} & 50.6{\scriptsize$\pm$1.5}          & 63.7          & 1.25          \\
 & \quad HumanEval & \textbf{67.5}{\scriptsize$\pm$1.4} & \textbf{76.2} & \textbf{1.76} & 56.7{\scriptsize$\pm$1.7}          & 69.5          & 1.64          \\
\midrule
\multirow{7}{*}{\rotatebox[origin=c]{90}{WeDLM-8B}} & \multicolumn{7}{l}{\textit{Math \& Science}} \\
 & \quad GSM8K     & \textbf{89.0}{\scriptsize$\pm$1.0} & \textbf{94.9} & \textbf{2.00} & 87.4{\scriptsize$\pm$1.0}          & 93.8          & 1.81          \\
 & \quad MATH-500  & \textbf{50.6}{\scriptsize$\pm$1.2} & 70.8          & 2.17          & 46.2{\scriptsize$\pm$1.8}          & \textbf{71.2} & \textbf{2.24} \\
 & \quad GPQA-D    & \textbf{49.5}{\scriptsize$\pm$2.3} & \textbf{89.9}          & \textbf{1.52} & 46.5{\scriptsize$\pm$2.1}          & 86.4 & 1.49          \\
\addlinespace[2pt]
 & \multicolumn{7}{l}{\textit{Code Generation}} \\
 & \quad MBPP      & \textbf{67.1}{\scriptsize$\pm$0.8} & \textbf{77.0} & \textbf{1.39} & 62.3{\scriptsize$\pm$1.1}          & 69.9          & 1.35          \\
 & \quad HumanEval & \textbf{75.0}{\scriptsize$\pm$1.2} & \textbf{83.5} & \textbf{1.83} & 71.3{\scriptsize$\pm$1.6}          & 80.5          & 1.76          \\
\bottomrule
\end{tabular}}
\end{table}

\subsection{Arbitrary versus Sequential Order}
Both decoders run the same forward pass, in which every [M] in a sliding window after the committed tokens receives a prediction, and the entropy of this prediction measures how confident the model is at that position. They differ only in which positions are committed after the pass (\cref{fig:decoding-order}). The \emph{arbitrary} order commits every position whose entropy is below a threshold $\gamma$, wherever it lies in the window, and the lowest-entropy position when none is below $\gamma$. The \emph{sequential} order commits only the leading run of positions below $\gamma$, and the leftmost [M] when this run is empty, so the committed tokens always form a prefix while one pass can still commit several tokens. We refer to decoding in this order as \emph{contiguous parallel decoding}. A token committed while an [M] to its left stays masked is a \emph{leap} token, and the skipped [M] is a \emph{bypass} token, whereas the sequential order has neither. Formal definitions of both orders and of the metrics are given in \cref{app:decoding}.

\paragraph{Setup.}
We evaluate WeDLM-7B-Base and WeDLM-8B-Base with the official evaluation prompts on math and science benchmarks (GSM8K~\citep{cobbe2021training}, MATH-500~\citep{lightman2023lets}, GPQA-D~\citep{rein2023gpqa}) and code benchmarks (MBPP~\citep{austin2021program}, HumanEval~\citep{chen2021evaluating}). Both orders use the threshold $\gamma=0.2$ of the official WeDLM evaluation and temperature 0.1. Every configuration is decoded 16 times with different seeds, and we report the mean and standard deviation of the accuracy over these runs, pass@16 and TPF.

\paragraph{Results.}
\cref{tab:decoding_order} shows that the sequential order is more accurate on every benchmark for both models, with the largest gain on code, the domain in which leaps are most frequent (\cref{sec:leap_bypass}). This accuracy is not paid for with diversity or speed, as pass@16 and TPF are both higher on most model--benchmark pairs and close on the rest. The freedom to commit any confident position therefore buys neither better answers nor faster decoding. The gain also holds with zero-shot prompts at every threshold (\cref{tab:order_gamma}).

\begin{figure}[t]
    \centering
    \includegraphics[width=\linewidth]{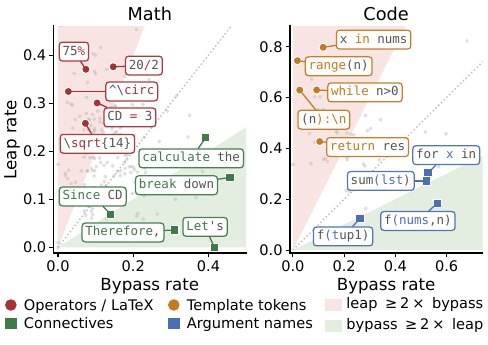}
    \caption{Leap rate versus bypass rate of each token under the arbitrary order on math (left) and code (right). Each grey dot is a token, and the shaded regions mark tokens that mostly leap (upper left) or are mostly bypassed (lower right). Representative tokens are shown within a short context (grey), with each target token colored by category.}
    \label{fig:leap_bypass_map}
\end{figure}

\begin{figure*}[t]
    \centering
    \includegraphics[width=\textwidth]{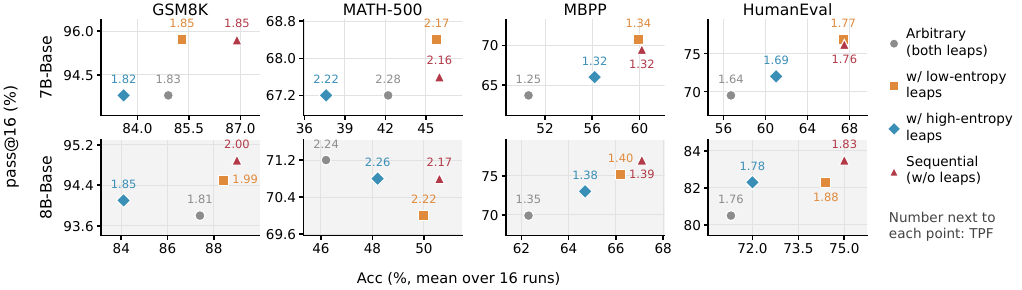}
    \caption{\looseness=-1 Leap-token ablation. Each point is one decoder, with accuracy (mean over 16 runs) on the x-axis, pass@16 on the y-axis and its TPF as the number next to it. Temperature 0.1, window 16, $\gamma=0.2$. \emph{Arbitrary} is the arbitrary order, with both kinds of leaps. In \emph{w/ low-entropy leaps}, steps with no mask below $\gamma$ fill the leftmost mask, which removes high-entropy leaps. In \emph{w/ high-entropy leaps}, steps with masks below $\gamma$ fill only the leading run of such masks, which removes low-entropy leaps. \emph{Sequential} is the sequential order without leaps.}
    \label{fig:leap-ablation}
\end{figure*}

\subsection{Which Tokens Leap and Which Are Bypassed}
\label{sec:leap_bypass}
To understand this difference, we measure for every token how often it is committed as a leap token and how often it is bypassed under the arbitrary order (\cref{fig:leap_bypass_map}). Leaps are not a corner case, as some tokens are committed as leaps in about two fifths of their occurrences on math and about four fifths on code.

The two roles fall on different kinds of tokens. Tokens that leap are predictable structural tokens like operators and \LaTeX{} symbols on math and the syntactic template on code (\texttt{in}, \texttt{range}, \texttt{while}). Tokens that are bypassed carry the decision of what comes next, such as connectives that open a reasoning step (\texttt{Let}, \texttt{Therefore}) and argument or variable names (\texttt{x}, \texttt{(nums}). The arbitrary order thus fixes the form of a statement before its content, and the content must then fit a frame chosen without it.

\subsection{The Cost of Leap Tokens}
A leap can arise in two situations (\cref{fig:decoding-order}). In a \emph{high-entropy} leap, no position is below $\gamma$ and the decoder commits the lowest-entropy position, which need not be the leftmost one. In a \emph{low-entropy} leap, several positions are below $\gamma$ and a confident position is committed beyond one that stays masked. The two names refer to the entropy of the committed token relative to the threshold $\gamma$, which is determined by the state of the whole step, and not to its rank among the positions of that step. A high-entropy leap commits the most confident position available, but none is confident. To separate their effects, we evaluate two intermediate decoders that each remove one kind of leap (\cref{app:decoding}). The decoder that keeps only low-entropy leaps fills the leftmost [M] when no position is below $\gamma$ and thereby removes high-entropy leaps. The decoder that keeps only high-entropy leaps commits only the leading run of positions below $\gamma$ and thereby removes low-entropy leaps. \cref{fig:leap-ablation} compares the four decoders with 16 runs each benchmark.

\paragraph{High-entropy leaps cause most of the degradation.}
\looseness=-1 Removing high-entropy leaps recovers almost the entire gap between the two orders. On MBPP with WeDLM-7B, accuracy rises from 50.6\% to 59.9\%, against 60.2\% for the sequential order, and the same holds on most model--benchmark pairs. Removing low-entropy leaps alone helps much less, and on most math settings it even falls below the arbitrary order. The damage therefore comes from the moments when the model is uncertain at every position. A high-entropy leap then commits the easiest token, typically a structural one, and fixes it before the uncertain positions on its left are decided.

\begin{figure}[!t]
    \centering
    \includegraphics[width=\columnwidth]{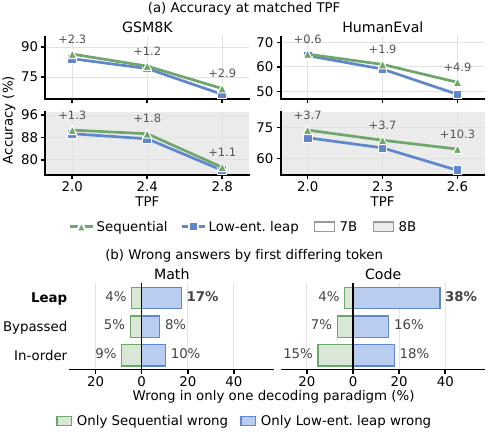}
    \caption{Low-ent.\ leap vs.\ the sequential order. (a) Accuracy at matched tokens per forward (TPF), where the numbers give the accuracy gain of Sequential. (b) Share of problems in each group that only one decoding paradigm answers wrong, grouped by the first token at which the two outputs differ, which is a leap token, a bypassed token, or a token committed in order.}
    \label{fig:low_leap_tpf_acc}
\end{figure}

\paragraph{Low-entropy leaps hinder accuracy.}
At the same TPF, the sequential order is more accurate than Low-ent.\ leap on both models, and the gap widens as decoding becomes more parallel (\cref{fig:low_leap_tpf_acc}a, with MATH-500 and MBPP in \cref{fig:low_leap_tpf_acc_appendix}). To locate the loss, we compare the two outputs of each problem and find the first token at which they differ (\cref{fig:low_leap_tpf_acc}b). When this token is committed in order, the two paradigms fail about equally often, so the difference merely leads to another path. When it is a leap token, the outcome is one-sided, as Low-ent.\ leap alone fails on 17\% of these problems on math and 38\% on code, against 4\% for the sequential order. A leap thus brings a small gain at a large risk. It only commits a token earlier, but when the two outputs diverge at that token, accuracy drops sharply (see the case study in \cref{app:case_study}).

\paragraph{Takeaway.}
\looseness=-1 The arbitrary order lowers the accuracy of causal DLMs on every benchmark, and pass@16 and TPF on most. High-entropy leaps account for most of this loss, and low-entropy leaps lower accuracy further at the same speed. We therefore adopt contiguous parallel decoding in the rest of the paper. The next section shows that this choice also makes the trajectory likelihood exactly computable.

\begin{figure*}[t]
  \centering
  \includegraphics[width=\textwidth]{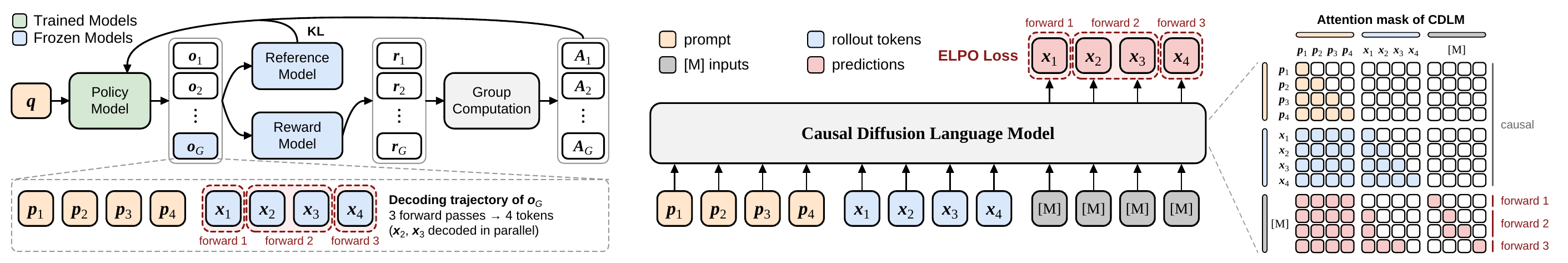}
  \caption{Overview of ELPO. On the left, GRPO uses rollouts from the causal DLM, where the trajectory of $\boldsymbol{o}_G$ decodes 4 tokens in 3 forward passes ($x_2, x_3$ in parallel). In the middle, one [M] per rollout token is appended, and all [M] inputs predict $x_1$--$x_4$ in a single forward pass, giving the exact likelihood of the trajectory (ELPO loss). On the right is the attention mask. Prompt and rollout tokens are causal, and each [M] attends to the prompt, the tokens committed before its forward pass, the [M] tokens at earlier positions of the same pass, and itself.}
  \label{fig:elpo_figure}
\end{figure*}
\section{Exact Likelihood Policy Optimization}

\cref{sec:analysis} shows that causal DLMs should decode in the sequential order, since committing tokens only from left to right preserves reasoning quality, while each forward pass can still commit several tokens in parallel. Beyond improving inference, this decoding order resolves a core bottleneck in RL for DLMs, namely computing the exact likelihood of a multi-step parallel rollout without replaying every decoding pass, which enables RL to directly optimize the parallel decoding policy used at inference.

\subsection{Current Problems}
Policy-gradient objectives require the likelihood of each rollout under the current policy. Existing RL methods for diffusion language models replace it with an approximation~\citep{zhao2025d1,tang2025wd1,ou2025principled,wang2025revolutionizing} or require a constrained sampler to compute it~\citep{wang2025d2}, so on causal DLMs they optimize a surrogate objective whose quality trades off bias, variance and computation cost. These approximations were developed for bidirectional DLMs, where the likelihood of a multi-step decoding trajectory is intractable. Building on causal attention and contiguous parallel decoding, we propose Exact Likelihood Policy Optimization (ELPO), which evaluates the objective exactly for the policy that generates the rollouts, in a single forward pass.

\subsection{Formulation}

\paragraph{Decoding trajectory.}
Let $q$ be the prompt and $o=(x_1,\dots,x_L)$ a rollout decoded in $T$ forward passes. We denote its decoding trajectory by $\tau=(\tau_1,\dots,\tau_T)$, where $\tau_t$ is the set of positions decoded in parallel at the $t$-th pass and $\{\tau_t\}_{t=1}^{T}$ is a partition of $\{1,\dots,L\}$. Let $\tau_{<t}=\bigcup_{s<t}\tau_s$ be the positions committed before the $t$-th pass, and let $t(i)$ denote the pass in which position $i$ is decoded. Under the sequential order, $\tau_{<t}$ is always a prefix of the rollout.

\paragraph{Exact trajectory likelihood.}
The tokens decoded in the same pass are sampled independently given the committed ones, so the trajectory likelihood factorizes as
\begin{equation}
  \pi_\theta(o \mid q)
  = \prod_{t=1}^{T}\prod_{i\in\tau_t}
    \pi_\theta\!\left(x_i \mid q,\, x_{\tau_{<t}}\right).
  \label{eq:traj-likelihood}
\end{equation}
Evaluating \cref{eq:traj-likelihood} naively requires replaying all $T$ forward passes. With the sequential decoding order, however, every committed token is preceded only by committed tokens, so under causal attention its hidden state stays the same in all later passes. We can therefore replay the whole trajectory at once. We append one [M] per rollout token and feed $z=(q,\,x_1,\dots,x_L,\,m_1,\dots,m_L)$, where $m_i$ is the [M] that takes the position of $x_i$. The prompt and the rollout tokens keep causal attention, while $m_i$ attends to
\begin{equation}
  \mathcal{V}(m_i)
    = \{q\}\cup\{x_j : j\in\tau_{<t(i)}\}
      \cup\{m_j : j\in\tau_{t(i)},\, j\le i\},
  \label{eq:mask}
\end{equation}
that is, the prompt, the tokens committed before its pass, and the [M] tokens of the same pass up to its own position. This is exactly the context of position $i$ in the $t(i)$-th decoding pass, so the prediction at $m_i$, denoted $p_\theta(\cdot\mid\mathcal{V}(m_i))$, recovers the corresponding factor of \cref{eq:traj-likelihood}.
\begin{equation}
  p_\theta\!\left(x_i\mid\mathcal{V}(m_i)\right)
    = \pi_\theta\!\left(x_i\mid q,\,x_{\tau_{<t(i)}}\right).
  \label{eq:one-pass}
\end{equation}
All $L$ factors, and hence $\log\pi_\theta(o\mid q) =\sum_{i=1}^{L}\log p_\theta(x_i\mid\mathcal{V}(m_i))$, are obtained in a single forward pass (\cref{fig:elpo_figure}).

\begin{table*}[t]
\centering
\caption{Main results. We compare ELPO with the base model and five RL baselines (GRPO, TraceRL, d1, ESPO and d2) on three math benchmarks and five code benchmarks. Each cell reports accuracy (\%, mean$\pm$std), and Avg is the mean over the benchmarks of the domain. The best result for each model is in bold.}
\label{tab:rl_main}
\small
\setlength{\tabcolsep}{3pt}
\resizebox{\textwidth}{!}{%
\begin{tabular}{llcccccccccc}
\toprule
 & & \multicolumn{4}{c}{Math} & \multicolumn{6}{c}{Code} \\
\cmidrule(lr){3-6} \cmidrule(lr){7-12}
Model & Method & MATH-500 & GSM8K & Olympiad & Avg & MBPP & MBPP+ & HumanEval & HumanEval+ & LCB & Avg \\
\midrule
WeDLM-7B & Base        & 32.8{\scriptsize$\pm$0.7} & 62.8{\scriptsize$\pm$1.4} & 9.3{\scriptsize$\pm$0.5} & 35.0 & 41.6{\scriptsize$\pm$1.7} & 45.4{\scriptsize$\pm$2.6} & 49.5{\scriptsize$\pm$4.1} & 45.6{\scriptsize$\pm$3.9} & 10.4{\scriptsize$\pm$1.0} & 38.5 \\
         & GRPO        & 48.4{\scriptsize$\pm$1.2} & 79.9{\scriptsize$\pm$0.9} & 16.6{\scriptsize$\pm$0.6} & 48.3 & 46.0{\scriptsize$\pm$1.7} & 49.1{\scriptsize$\pm$3.7} & 56.1{\scriptsize$\pm$2.7} & 51.2{\scriptsize$\pm$2.1} & 12.4{\scriptsize$\pm$1.2} & 43.0 \\
         & TraceRL     & 38.5{\scriptsize$\pm$0.6} & 74.0{\scriptsize$\pm$1.2} & 12.8{\scriptsize$\pm$0.6} & 41.8 & 44.5{\scriptsize$\pm$1.7} & 47.2{\scriptsize$\pm$3.9} & 54.3{\scriptsize$\pm$2.1} & 49.7{\scriptsize$\pm$1.5} & 11.3{\scriptsize$\pm$0.8} & 41.4 \\
         & d1          & 39.2{\scriptsize$\pm$1.8} & 74.2{\scriptsize$\pm$1.4} & 13.1{\scriptsize$\pm$1.9} & 42.2 & 47.5{\scriptsize$\pm$1.1} & 48.8{\scriptsize$\pm$0.8} & 55.3{\scriptsize$\pm$3.0} & 50.8{\scriptsize$\pm$3.2} & 12.4{\scriptsize$\pm$0.6} & 43.0 \\
         & ESPO        & 40.0{\scriptsize$\pm$0.5} & 78.1{\scriptsize$\pm$1.3} & 13.8{\scriptsize$\pm$0.5} & 44.0 & 45.1{\scriptsize$\pm$0.7} & 48.3{\scriptsize$\pm$1.0} & 52.4{\scriptsize$\pm$0.7} & 48.6{\scriptsize$\pm$0.6} & 11.1{\scriptsize$\pm$1.2} & 41.1 \\
         & d2          & 48.4{\scriptsize$\pm$0.5} & 83.2{\scriptsize$\pm$1.1} & 16.4{\scriptsize$\pm$0.9} & 49.3 & 47.8{\scriptsize$\pm$0.8} & 49.2{\scriptsize$\pm$1.9} & 54.4{\scriptsize$\pm$3.4} & 49.9{\scriptsize$\pm$2.9} & 13.1{\scriptsize$\pm$0.6} & 42.9 \\
         & ELPO (ours) & \textbf{49.9}{\scriptsize$\pm$0.5} & \textbf{83.9}{\scriptsize$\pm$0.7} & \textbf{20.1}{\scriptsize$\pm$1.0} & \textbf{51.3} & \textbf{53.7}{\scriptsize$\pm$0.6} & \textbf{53.8}{\scriptsize$\pm$0.8} & \textbf{58.4}{\scriptsize$\pm$3.8} & \textbf{54.0}{\scriptsize$\pm$2.7} & \textbf{13.8}{\scriptsize$\pm$0.9} & \textbf{46.7} \\
\midrule
WeDLM-8B & Base        & 46.0{\scriptsize$\pm$2.2} & 81.3{\scriptsize$\pm$1.1} & 17.4{\scriptsize$\pm$1.0} & 48.2 & 48.6{\scriptsize$\pm$2.0} & 46.4{\scriptsize$\pm$1.3} & 51.2{\scriptsize$\pm$3.4} & 45.7{\scriptsize$\pm$3.2} & 8.8{\scriptsize$\pm$1.9} & 40.1 \\
         & GRPO        & 51.8{\scriptsize$\pm$0.7} & 82.8{\scriptsize$\pm$1.5} & 22.6{\scriptsize$\pm$1.5} & 52.4 & 53.8{\scriptsize$\pm$0.7} & 48.2{\scriptsize$\pm$1.7} & 55.5{\scriptsize$\pm$2.2} & 51.8{\scriptsize$\pm$2.2} & 8.4{\scriptsize$\pm$0.3} & 43.5 \\
         & TraceRL     & 52.6{\scriptsize$\pm$1.2} & 84.2{\scriptsize$\pm$0.9} & 22.6{\scriptsize$\pm$1.9} & 53.1 & 47.0{\scriptsize$\pm$0.6} & 44.5{\scriptsize$\pm$1.9} & 56.1{\scriptsize$\pm$3.8} & 50.0{\scriptsize$\pm$3.4} & 9.9{\scriptsize$\pm$1.1} & 41.5 \\
         & d1          & 49.7{\scriptsize$\pm$2.3} & 83.4{\scriptsize$\pm$1.7} & 19.4{\scriptsize$\pm$0.9} & 50.8 & 49.2{\scriptsize$\pm$1.1} & 47.4{\scriptsize$\pm$1.6} & 54.1{\scriptsize$\pm$4.9} & 48.6{\scriptsize$\pm$4.5} & 12.8{\scriptsize$\pm$1.1} & 42.4 \\
         & ESPO        & 47.6{\scriptsize$\pm$1.2} & 83.2{\scriptsize$\pm$0.9} & 19.2{\scriptsize$\pm$0.6} & 50.0 & 48.5{\scriptsize$\pm$1.7} & 47.2{\scriptsize$\pm$2.3} & 55.6{\scriptsize$\pm$0.6} & 51.4{\scriptsize$\pm$1.7} & 9.8{\scriptsize$\pm$0.6} & 42.5 \\
         & d2          & 46.7{\scriptsize$\pm$1.0} & 82.1{\scriptsize$\pm$1.8} & 16.6{\scriptsize$\pm$0.8} & 48.5 & 51.2{\scriptsize$\pm$0.8} & 51.7{\scriptsize$\pm$0.7} & 56.3{\scriptsize$\pm$6.7} & 51.4{\scriptsize$\pm$6.4} & 10.4{\scriptsize$\pm$1.5} & 44.2 \\
         & ELPO (ours) & \textbf{60.7}{\scriptsize$\pm$1.3} & \textbf{88.7}{\scriptsize$\pm$1.0} & \textbf{27.4}{\scriptsize$\pm$1.0} & \textbf{58.9} & \textbf{66.5}{\scriptsize$\pm$0.9} & \textbf{60.4}{\scriptsize$\pm$2.0} & \textbf{76.7}{\scriptsize$\pm$3.6} & \textbf{70.7}{\scriptsize$\pm$3.3} & \textbf{13.9}{\scriptsize$\pm$0.6} & \textbf{57.6} \\
\bottomrule
\end{tabular}}
\end{table*}

\paragraph{Policy optimization.}
We plug this exact likelihood into GRPO~\citep{shao2024deepseekmath}. For each prompt $q$, we sample $G$ rollouts $\{o_g\}_{g=1}^{G}$ with rewards $\{r_g\}_{g=1}^{G}$ from the old policy. Each rollout receives a group-normalized advantage
\begin{equation}
  \hat{A}_g
    = \frac{r_g-\operatorname{mean}(r_1,\dots,r_G)}{\operatorname{std}(r_1,\dots,r_G)},
  \label{eq:advantage}
\end{equation}
which is shared by all of its tokens. For rollout $o_g$ with trajectory $\tau^{g}$, let $m_{g,i}$ be the [M] appended for its token $x_{g,i}$ and $\mathcal{V}(m_{g,i})$ its visible set in \cref{eq:mask}. By \cref{eq:one-pass}, the importance ratio of each token is
\begin{equation}
  \rho_{g,i}
    = \frac{p_\theta\!\left(x_{g,i}\mid \mathcal{V}(m_{g,i})\right)}
           {p_{\theta_{\mathrm{old}}}\!\left(x_{g,i}\mid \mathcal{V}(m_{g,i})\right)},
  \label{eq:ratio}
\end{equation}
where the numerator and the denominator are each read from a single forward pass. The policy is regularized towards a reference policy with parameters $\theta_{\mathrm{ref}}$ through the per-token KL term
\begin{equation}
  \mathbb{D}_{\mathrm{KL}}^{(g,i)}
    = \delta_{g,i} - \log \delta_{g,i} - 1,
  \label{eq:kl}
\end{equation}
where $\delta_{g,i} = p_{\theta_{\mathrm{ref}}}(x_{g,i}\mid \mathcal{V}(m_{g,i})) \,/\, p_\theta(x_{g,i}\mid \mathcal{V}(m_{g,i}))$. With the advantage, the importance ratio and the KL term defined above, ELPO maximizes the clipped objective of GRPO averaged over rollouts and tokens,
\begin{multline}
  \mathcal{J}(\theta) =
    \mathbb{E}_{q,\,\{o_g\}_{g=1}^{G}\sim\pi_{\theta_{\mathrm{old}}}(\cdot\mid q)}
    \Bigg[ \frac{1}{G}\sum_{g=1}^{G}\frac{1}{L_g}\sum_{i=1}^{L_g} \\
  \Big( \min\!\big(\rho_{g,i}\hat{A}_g,
    \operatorname{clip}(\rho_{g,i},1-\epsilon,1+\epsilon)\hat{A}_g\big)
    -\beta\,\mathbb{D}_{\mathrm{KL}}^{(g,i)} \Big) \Bigg],
  \label{eq:grpo}
\end{multline}
where $L_g$ is the length of rollout $o_g$, $\epsilon$ is the clipping range, and $\beta$ is the KL coefficient. The objective has the same form as standard GRPO, except that the ratio $\rho_{g,i}$ in \cref{eq:ratio} is computed from the exact likelihood of the trajectory that generated $o_g$, so the full policy loss in \cref{eq:grpo} costs one forward pass per rollout.

\section{Experiment}

We compare ELPO with existing RL methods on causal DLMs and empirically investigate whether it is more accurate at the threshold used in training and at others (\cref{sec:main_results}), whether its advantage holds across decoding speeds (\cref{sec:pareto}), and how it behaves during training (\cref{sec:dynamics}).

\subsection{Experimental Setup}
\label{sec:setup}

\paragraph{Backbones.}
We use WeDLM-7B-Base and WeDLM-8B-Base~\citep{wedlm2025}, which perform token-level parallel masked decoding under causal attention at a parameter scale suited to reasoning tasks. They are adapted from Qwen2.5-7B~\citep{qwen2024qwen25} and Qwen3-8B~\citep{yang2025qwen3}, which differ in depth, attention design and pretraining data.

\paragraph{Baselines.}
We compare against GRPO~\citep{shao2024deepseekmath}, which treats the model as an autoregressive policy, and against four RL methods for DLMs, namely d1~\citep{zhao2025d1}, ESPO~\citep{ou2025principled}, TraceRL~\citep{wang2025revolutionizing} and d2~\citep{wang2025d2}. All methods share the rollouts, rewards, LoRA configuration~\citep{hu2021lora} and optimizer, and differ only in the likelihood they use.

\paragraph{Datasets and evaluation.}
We train on the training split of MATH~\citep{hendrycks2021measuring} for math and of MBPP~\citep{austin2021program} for code, with correctness as the only reward. We evaluate on MATH-500~\citep{lightman2023lets}, GSM8K~\citep{cobbe2021training} and OlympiadBench~\citep{he2024olympiadbench} for math, and on MBPP, MBPP+~\citep{liu2023your}, HumanEval~\citep{chen2021evaluating}, HumanEval+ and LiveCodeBench~\citep{jain2024livecodebench} for code (\cref{tab:rl_main}). Training and the main evaluation use the threshold $\gamma=0.8$, at which the base models commit about two to three tokens per forward pass. Further details are given in \cref{app:details}.

\subsection{Main Results}
\label{sec:main_results}

\begin{figure*}
  \centering
  \includegraphics[width=\textwidth]{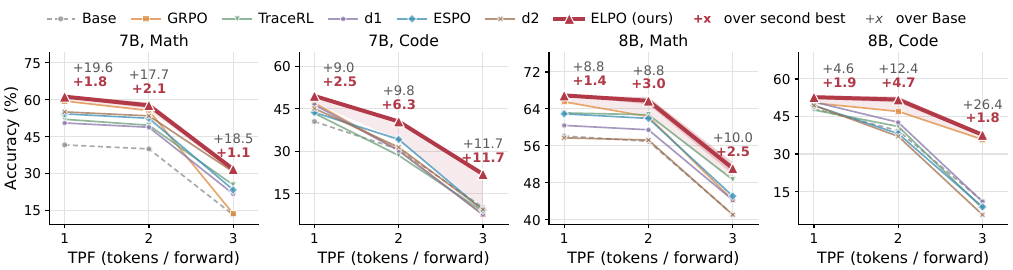}
  \caption{Accuracy versus tokens per forward (TPF) after RL at TPF 1, 2 and 3. The numbers above each ELPO point give its gain in percentage points over Base (upper, gray) and over the second-best method (lower, bold), and the shaded area marks the gap to the second-best method.}
  \label{fig:tpf_acc}
\end{figure*}

\paragraph{Exactness and policy match both contribute.}
All methods share the same clipped policy-gradient objective and differ only in the likelihood they use, which lets us separate two factors. The first is exactness. d1, ESPO, TraceRL and d2 approximate the likelihood of the decoding trajectory in different ways, and none of them is the strongest across settings, as d2 leads on 7B math and 8B code and TraceRL on 8B math. Replacing the approximation by the exact likelihood gives ELPO the best average accuracy in all four settings, with a margin of 2.0 to 13.4 points over the strongest baseline. The second is the policy. GRPO also uses an exact likelihood, but of the autoregressive next-token decoding policy rather than of the parallel decoder used at inference. It is competitive with the diffusion baselines, yet ELPO is more accurate in every setting. The gain of ELPO thus comes from optimizing an exact likelihood of the same policy that is deployed.

\paragraph{The gain over the base model holds at every decoding speed.}
An RL method could raise accuracy simply by making the model less confident, which commits fewer tokens per pass. To rule this out, we compare ELPO with the base model at the same TPF (\cref{sec:pareto}). ELPO is consistently more accurate at every speed, and in most settings its gain grows as decoding becomes more parallel. On code with the larger backbone, it rises from about 5 points at TPF 1 to more than 25 points at TPF 3.

\begin{table}[t]
\centering
\caption{Average accuracy (\%) at different entropy thresholds $\gamma$. All methods are trained with $\gamma=0.8$ and evaluated with the checkpoints of \cref{tab:rl_main}. The best result for each model is in bold.}
\label{tab:rl_gamma}
\small
\setlength{\tabcolsep}{3pt}
\resizebox{\columnwidth}{!}{%
\begin{tabular}{@{}llcccccccc@{}}
\toprule
 & & \multicolumn{4}{c}{Math} & \multicolumn{4}{c}{Code} \\
\cmidrule(lr){3-6} \cmidrule(l){7-10}
Model & Method & 0.8 & 0.6 & 0.4 & 0.2 & 0.8 & 0.6 & 0.4 & 0.2 \\
\midrule
WeDLM-7B & Base        & 35.0 & 40.1 & 41.8 & 42.1 & 38.5 & 46.6 & 49.7 & 50.9 \\
         & GRPO        & 48.3 & 53.4 & 56.5 & 57.3 & 43.0 & 51.3 & 53.2 & 55.3 \\
         & TraceRL     & 41.8 & 48.3 & 50.1 & 51.0 & 41.4 & 49.7 & 51.3 & 53.0 \\
         & d1          & 42.2 & 47.8 & 49.4 & 49.8 & 43.0 & 51.3 & 54.3 & 55.5 \\
         & ESPO        & 44.0 & 49.9 & 53.1 & 53.5 & 41.1 & 47.9 & 50.2 & 51.5 \\
         & d2          & 49.3 & 52.7 & 54.4 & 54.9 & 42.9 & 50.7 & 53.5 & 54.2 \\
         & ELPO (ours) & \textbf{51.3} & \textbf{56.0} & \textbf{58.1} & \textbf{58.4} & \textbf{46.7} & \textbf{54.1} & \textbf{56.1} & \textbf{57.6} \\
\midrule
WeDLM-8B & Base        & 48.2 & 55.1 & 55.6 & 57.6 & 40.1 & 54.5 & 54.6 & 58.0 \\
         & GRPO        & 52.4 & 58.5 & 60.7 & 63.4 & 43.5 & 53.5 & 55.4 & 57.6 \\
         & TraceRL     & 53.1 & 60.6 & 61.9 & 63.4 & 41.5 & 53.7 & 56.0 & 58.9 \\
         & d1          & 50.8 & 57.5 & 58.5 & 59.7 & 42.4 & 55.1 & 56.5 & 58.9 \\
         & ESPO        & 50.0 & 58.2 & 59.5 & 61.0 & 42.5 & 54.0 & 55.8 & 58.3 \\
         & d2          & 48.5 & 54.9 & 56.2 & 56.8 & 44.2 & 53.8 & 56.2 & 57.7 \\
         & ELPO (ours) & \textbf{58.9} & \textbf{63.5} & \textbf{64.0} & \textbf{65.0} & \textbf{57.6} & \textbf{60.6} & \textbf{61.4} & \textbf{62.4} \\
\bottomrule
\end{tabular}}
\end{table}

\paragraph{ELPO remains the best method at every threshold.}
We evaluate the same checkpoints at $\gamma\in\{0.6, 0.4, 0.2\}$ to test whether the comparison depends on this choice (\cref{tab:rl_gamma}, with curves in \cref{app:thresholds}). ELPO has the highest average accuracy for both models and both domains at all four thresholds, although it was trained at only one of them. The advantage of ELPO is thus largest where decoding is most parallel.


\subsection{Accuracy-Speed Pareto Curve}
\label{sec:pareto}

\looseness=-1 A comparison at a fixed threshold mixes two effects, because RL changes the entropy of the model and thereby the number of tokens that the same $\gamma$ commits per pass. We therefore decode every method at several thresholds and compare the methods at a TPF of 1, 2 and 3 (\cref{fig:tpf_acc}). Accuracy is averaged per domain over the benchmarks given in \cref{app:details}.

\paragraph{ELPO dominates the whole accuracy-speed frontier.}
ELPO is the most accurate method at every speed in every setting. At TPF 1, which is how an autoregressive model decodes, it stays ahead of GRPO, so training on parallel trajectories does not sacrifice sequential reasoning. Decoding twice as fast, it is still at least as accurate as the base model at TPF 1, so the gain from RL outweighs the cost of parallel decoding. This cost also shrinks with the strength of the backbone. On the larger model, doubling the speed costs ELPO about one point instead of several, which suggests that stronger models tolerate more tokens per pass. On WeDLM-8B, ELPO at TPF 2 is already at least as accurate as every other method at TPF 1. Its lead is largest under parallel decoding because it is rewarded through the parallel commits themselves, so it learns not only what to generate but also when several tokens can be committed at once.

\subsection{Training Dynamics}
\label{sec:dynamics}
\begin{figure}
  \centering
  \includegraphics[width=\columnwidth]{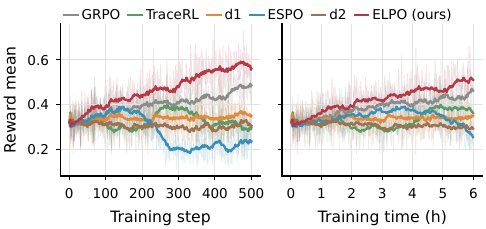}
  \caption{Training dynamics of the RL methods on WeDLM-8B-Base math. The left panel shows the training reward against the training step, and the right panel against wall-clock training time over the first 6 hours. Faint lines show the raw reward and solid lines its moving average. }
  \label{fig:training_dynamics}
\end{figure}

\cref{fig:training_dynamics} shows the training reward of all methods on WeDLM-8B-Base math under the same learning rate and threshold. The four methods with an approximate likelihood, d1, ESPO, TraceRL and d2, do not improve stably, as their reward stalls, or rises briefly and then collapses. GRPO and ELPO compute the likelihood exactly, and their reward rises throughout training. The two differ only in the policy they optimize. GRPO optimizes the autoregressive next-token decoding policy, whereas ELPO optimizes the parallel decoding policy that generates the rollouts and is used at evaluation. ELPO is ahead of GRPO from the first steps and reaches the final reward of GRPO well before the end of training, and the right panel shows the same comparison against wall-clock time. The exact likelihood of the executed policy thus yields a training signal that is both stable and efficient.

\section{Conclusion}
The decoding order of a causal diffusion language model (DLM) determines both how well it decodes and how well it can be trained. Building on this insight, we present \emph{cd1}, a unified framework for decoding and reinforcing causal DLMs. We identify that committing tokens out of order produces leap tokens that degrade causal DLMs at inference, and adopt contiguous parallel decoding to remove them while still committing several tokens per forward pass. Furthermore, we propose Exact Likelihood Policy Optimization (ELPO), which optimizes the contiguous parallel decoding policy that is executed at inference rather than an approximation of it. \emph{cd1} achieves the highest average accuracy on math and code for both backbones, and keeps this advantage at every threshold and at every decoding speed. We also show that ELPO's gradient matches that of replaying every decoding step, and that in the same inference engine \emph{cd1} decodes up to 2.6$\times$ faster than an autoregressive model of equal accuracy.

\bibliography{paper}
\bibliographystyle{icml2026}

\newpage
\appendix
\onecolumn
\section{Decoding Orders and Metrics}
\label{app:decoding}
\subsection{Decoding orders}
\paragraph{Decoding as a sequence of commit sets.}
Let $q$ be the prompt and $o=(x_1,\dots,x_L)$ the response. A causal DLM decodes $o$ in $T$ forward passes. At pass $t$, let $\tau_{<t}$ be the positions committed so far and $W_t$ the window of the $w$ leftmost uncommitted positions, each filled with [M]. One forward pass predicts every masked position and its entropy $\mathcal{H}$,
\begin{equation}
  p_i^{t} = \pi_\theta\!\left(x_i \mid q,\, x_{\tau_{<t}}\right),
  \qquad
  H_i^{t} = \mathcal{H}\!\left[p_i^{t}\right],
  \qquad i\in W_t ,
  \label{eq:step}
\end{equation}
and the decoder commits a set $\tau_t\subseteq W_t$ by sampling $x_i\sim p_i^{t}$ for $i\in\tau_t$, so that $\tau_{<t+1}=\tau_{<t}\cup\tau_t$. Let $\ell_t=\min W_t$ be the leftmost mask, $A_t=\{i\in W_t : H_i^{t}<\gamma\}$ the confident positions under the entropy threshold $\gamma$, and
\begin{equation}
  R_t=\{\ell_t,\dots,\ell_t+\max(n_t,1)-1\}
  \label{eq:leading-run}
\end{equation}
the leading run of confident positions, where $n_t$ is the number of consecutive confident positions starting at $\ell_t$, with $R_t=\{\ell_t\}$ if $\ell_t$ is not confident.

\paragraph{Decoders.}
Every decoder we consider has a parallel branch $P_t$, used when some position is confident, and a fallback branch $F_t$, used when none is.
\begin{equation}
  \tau_t =
  \begin{cases}
    P_t, & A_t\neq\emptyset,\\[2pt]
    F_t, & A_t=\emptyset .
  \end{cases}
  \label{eq:commit}
\end{equation}
The parallel branch commits either every confident position ($P_t=A_t$) or only the leading run ($P_t=R_t$), and the fallback either the most confident position ($F_t=\{\arg\min_{i\in W_t}H_i^{t}\}$) or the leftmost mask ($F_t=\{\ell_t\}$). The arbitrary and the sequential order and the two intermediate decoders of the leap-token ablation are the four combinations.
\begin{alignat}{3}
  &\text{Arbitrary} &\quad& P_t=A_t, &\quad& F_t=\{\arg\min\nolimits_{i\in W_t}H_i^{t}\}, \label{eq:arbitrary}\\
  &\text{Sequential} && P_t=R_t, && F_t=\{\ell_t\}, \label{eq:sequential}\\
  &\text{w/ low-entropy leaps} && P_t=A_t, && F_t=\{\ell_t\}, \label{eq:no-high-leap}\\
  &\text{w/ high-entropy leaps} && P_t=R_t, && F_t=\{\arg\min\nolimits_{i\in W_t}H_i^{t}\}. \label{eq:no-low-leap}
\end{alignat}
Under the sequential order $\tau_t=R_t$ in every pass, so $\tau_{<t}$ is always a prefix $\{1,\dots,|\tau_{<t}|\}$ while one pass can still commit several tokens. Under every decoder the response is generated with the trajectory likelihood of \cref{eq:traj-likelihood}.

\paragraph{Leap and bypass tokens.}
A committed position $i\in\tau_t$ is a \emph{leap} token if a mask to its left stays uncommitted, i.e., there is $j\in W_t\setminus\tau_t$ with $j<i$, and such a $j$ is a \emph{bypass} token. A leap is \emph{low-entropy} if it comes from the parallel branch $P_t=A_t$ and \emph{high-entropy} if it comes from the fallback branch $F_t=\{\arg\min_{i\in W_t}H_i^{t}\}$, whereas the choices $P_t=R_t$ and $F_t=\{\ell_t\}$ never produce leaps. Each intermediate decoder therefore removes one kind of leap, and the sequential order removes both.

\subsection{Metrics}
Let $\mathcal{D}$ be a benchmark with $N$ problems. Each problem $n$ is decoded in $K$ independent runs, where $c_{n,k}\in\{0,1\}$ indicates whether run $k$ solves problem $n$, and the scored span of that response (up to the scored answer) has $L_{n,k}$ tokens decoded in $T_{n,k}$ forward passes. The mean accuracy averages the accuracy of each run over the $K$ runs, and we report the standard deviation of $\mathrm{Acc}_k$ over the runs. Pass@$K$ counts a problem as solved if at least one of its runs is correct, and tokens per forward (TPF) is the number of scored tokens per forward pass, averaged over the runs.
\begin{gather}
  \mathrm{Acc}_k = \frac{1}{N}\sum_{n=1}^{N} c_{n,k},
  \qquad
  \mathrm{Acc} = \frac{1}{K}\sum_{k=1}^{K}\mathrm{Acc}_k ,
  \qquad
  \mathrm{Pass@}K = \frac{1}{N}\sum_{n=1}^{N}\max_{1\le k\le K} c_{n,k} , \label{eq:acc}\\
  \mathrm{TPF}_k = \frac{\sum_{n=1}^{N} L_{n,k}}{\sum_{n=1}^{N} T_{n,k}},
  \qquad
  \mathrm{TPF} = \frac{1}{K}\sum_{k=1}^{K}\mathrm{TPF}_k . \label{eq:tpf}
\end{gather}

\section{Experiment Details}
\label{app:details}

\paragraph{Rollout.}
All RL experiments decode with contiguous parallel decoding (\cref{eq:sequential}). In every forward pass, the model predicts the [M] positions of a sliding window of 16 tokens after the decoded prefix and commits the leading run of positions whose entropy is below the threshold $\gamma$, or the leftmost position if there is none. We use $\gamma=0.8$ for training rollouts and for the main evaluation, and generate at most 1024 new tokens. The number of forward passes is therefore not fixed in advance but follows from the confidence of the model, and we report it as tokens per forward (\cref{eq:tpf}).

\subsection{Training}
We implement ELPO on top of the official WeDLM inference engine. WeDLM-7B-Base is built on Qwen2.5-7B~\citep{qwen2024qwen25}, which has 28 layers of width 3584 and is pretrained on 18 trillion tokens with support for 29 languages. WeDLM-8B-Base is built on Qwen3-8B~\citep{yang2025qwen3}, which has 36 layers of width 4096, replaces the attention bias of its predecessor with query-key normalization, and is pretrained on 36 trillion tokens covering 119 languages and dialects. For training, we employ Low-Rank Adaptation (LoRA)~\citep{hu2021lora} with a rank of $r=128$ and scaling factor $\alpha=64$ on all attention and feed-forward projection matrices. The base weights are frozen, and the model with the adapter disabled serves as the reference policy of the KL term.

Training used 8 prompts per GPU and step with a group of 8 rollouts per prompt (256 rollouts per step), a sampling temperature of 0.7. We optimized the model using the AdamW optimizer with parameters $\beta_1=0.9$, $\beta_2=0.99$, weight decay of 0.1, a constant learning rate of $5\times10^{-6}$, and gradient clipping at 0.2. The importance ratio is clipped to $[0.8, 1.2]$ and the KL term has weight $10^{-3}$. The advantage of a rollout is its reward standardized within the group of its prompt, and groups whose rewards are all equal are dropped.

\paragraph{Baselines.}
All baselines are trained in the same codebase and share the rollouts, rewards, LoRA configuration and optimizer of ELPO, and they differ only in the likelihood that enters the importance ratio and the KL term. \emph{GRPO} uses the next-token likelihood of the response from one causal forward pass, which treats the model as an autoregressive policy. \emph{d1}~\citep{zhao2025d1} masks the whole response, randomly masks each token in the prompt with a probability $p_{\mathrm{mask}}=0.15$, and reads the per-token likelihood from one forward pass. \emph{ESPO}~\citep{ou2025principled} uses a sequence-level evidence lower bound estimated with two Monte Carlo samples with complementary masks over blocks, together with a sequence-level importance ratio. \emph{TraceRL}~\citep{wang2025revolutionizing} evaluates the decoding trajectory after merging several consecutive decoding steps into one. \emph{d2}~\citep{wang2025d2} uses its any-order estimator, which follows the decoding trajectory but treats the [M] tokens of each step as independent.

\subsection{Reward Functions, RL Training, and Evaluation Datasets}
We use correctness as the only reward signal and add no reward for the format of the response. In both domains the prompt is a single user turn in the chat template of the model without few-shot examples, and the response starts from the fixed prefix \texttt{Let me think through the problem step by step.}

\paragraph{Math.}
For the math task, we conduct RL on the training split of the MATH dataset~\citep{hendrycks2021measuring} (7{,}500 problems). The instruction appended to each problem is \texttt{Please reason step by step, and put your final answer within \textbackslash boxed\{\}.} The reward is 1 when the content of the last complete \texttt{\textbackslash boxed\{\}} is equivalent to the reference answer under the standard MATH answer normalization, and 0 otherwise, including responses without a complete \texttt{\textbackslash boxed\{\}}. We evaluate on MATH-500, GSM8K~\citep{cobbe2021training} and the open-ended, text-only English mathematics subset of OlympiadBench~\citep{he2024olympiadbench}. At evaluation an answer also counts as correct if it is numerically equal to the reference.

\paragraph{Coding.}
For the coding task, we train on MBPP~\citep{austin2021program}. Of its 974 problems, tasks 11--510 form the test split (500 problems) and the remaining 474 problems are used for training. The prompt contains the problem statement and its test assertions, followed by the instruction \texttt{First think through the problem step by step. Then write the final solution as a single Python code block.} The program is taken from the last complete Python code block that contains a function definition and is executed in a sandbox with time and memory limits. Following d1~\citep{zhao2025d1}, the reward is the fraction of the test assertions that pass instead of a binary reward, and 0 if the response contains no such code block. At evaluation a problem counts as solved only if all tests pass. We evaluate on the MBPP test split, MBPP+~\citep{liu2023your} (the 224 test problems that are part of MBPP+), HumanEval~\citep{chen2021evaluating}, HumanEval+ and LiveCodeBench~\citep{jain2024livecodebench} (release v6 with its official prompt and judge, and at most 2048 new tokens).

\subsection{Evaluation Details}
\paragraph{Decoding-order analysis.}
The comparison in \cref{tab:decoding_order} uses the base models with the official few-shot evaluation prompts and answer extraction of WeDLM, $\gamma=0.2$, temperature 0.1 and $K=16$ runs. Each benchmark is evaluated on the full problem file of the official WeDLM evaluator. The leap-token ablation (\cref{fig:leap-ablation}) uses the same settings. The leap and bypass rates (\cref{fig:leap_bypass_map}) are measured under greedy decoding on every fourth problem of GSM8K, MATH-500 and MBPP and on all problems of HumanEval, pooled over the two models.

\paragraph{Main results.}
For \cref{tab:rl_main}, all methods are decoded with $\gamma=0.8$ and temperature 0.1. Each benchmark is decoded in $K=4$ runs with different seeds, and we report the mean and the sample standard deviation of the accuracy over the runs (\cref{eq:acc}).

\paragraph{Accuracy--TPF curves.}
For \cref{fig:tpf_acc}, every method is decoded at three thresholds per benchmark, chosen on a small calibration subset so that its TPF is about 1, 2 and 3 ($\gamma=0$ gives TPF 1). The accuracy of a domain is the unweighted mean over its benchmarks. On code, MBPP and HumanEval are represented by their stricter versions, so the mean is over MBPP+, HumanEval+ and LiveCodeBench. The code averages in \cref{tab:rl_main,tab:rl_gamma} additionally include MBPP and HumanEval. The values at TPF 1, 2 and 3 are read from the piecewise-linear curve through the three points of each method, and the band around ELPO shows $\pm$ one standard deviation over runs.

\section{Results at Other Thresholds}
\label{app:thresholds}
\begin{figure}[!htb]
  \centering
  \includegraphics[width=\textwidth]{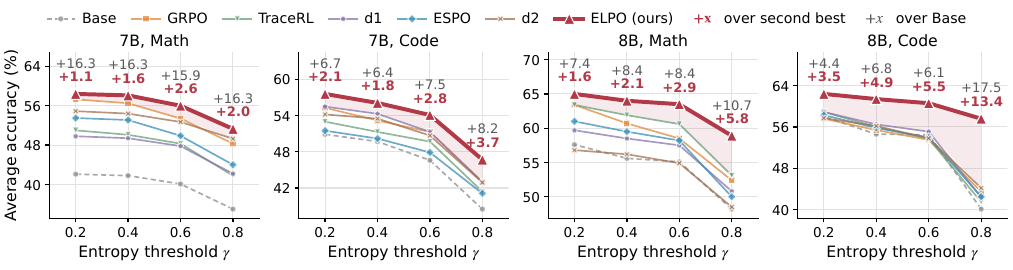}
  \caption{Average accuracy of WeDLM-Base after RL at different entropy thresholds $\gamma$. All methods are trained with $\gamma=0.8$ and evaluated with the checkpoints and the protocol of \cref{tab:rl_main}, where accuracy is the mean over the benchmarks of the domain. The two numbers above each ELPO point give its gain in percentage points at that threshold over Base (upper, gray) and over the second-best method (lower, bold), and the shaded area marks the gap to the second-best method.}
  \label{fig:rl_gamma}
\end{figure}

\cref{tab:order_gamma} compares the two decoding orders on the base models with the zero-shot prompts of the RL experiments at four thresholds, and the sequential order has the higher average accuracy in all sixteen cases. \cref{fig:rl_gamma} plots the average accuracy of all RL methods at the four thresholds (the values of \cref{tab:rl_gamma}).

\begin{table}[t]
\centering
\caption{Sequential vs.\ arbitrary decoding order of the base models with the zero-shot prompts. Each cell reports the average accuracy (\%) over the math or code benchmarks of \cref{tab:rl_main} (sequential / arbitrary).}
\label{tab:order_gamma}
\small
\setlength{\tabcolsep}{4pt}
\begin{tabular}{@{}lcccc@{}}
\toprule
 & \multicolumn{2}{c}{WeDLM-7B} & \multicolumn{2}{c}{WeDLM-8B} \\
\cmidrule(lr){2-3} \cmidrule(l){4-5}
$\gamma$ & Math & Code & Math & Code \\
\midrule
0.8 & \textbf{35.0} / 32.0 & \textbf{38.5} / 35.1 & \textbf{48.2} / 46.1 & \textbf{40.1} / 35.2 \\
0.6 & \textbf{40.1} / 37.0 & \textbf{46.6} / 42.0 & \textbf{55.1} / 52.0 & \textbf{54.5} / 45.4 \\
0.4 & \textbf{41.8} / 39.3 & \textbf{49.7} / 44.8 & \textbf{55.6} / 54.2 & \textbf{54.6} / 48.5 \\
0.2 & \textbf{42.1} / 40.8 & \textbf{50.9} / 47.0 & \textbf{57.6} / 54.5 & \textbf{58.0} / 53.8 \\
\bottomrule
\end{tabular}
\end{table}

\section{Decoding Throughput}
\label{app:throughput}
TPF counts forward passes, but a forward pass of WeDLM processes a window of positions for every sequence and therefore costs more than a forward pass of an autoregressive model. This section measures the wall-clock throughput of decoding and compares it with the autoregressive model at equal accuracy.

\paragraph{Setup.}
We compare WeDLM-8B-Base, WeDLM-8B-Base with the ELPO adapter of \cref{tab:rl_main}, and the autoregressive Qwen3-8B-Base on MATH-500 and HumanEval. All three run in the official WeDLM inference engine, so that the comparison is not affected by differences between serving systems. For the autoregressive model we add a decoding mode to this engine that feeds one position per sequence in every pass and reuses its key-value cache and attention kernels. The prompts, the stopping rule and the answer extraction are those of the RL experiments. We decode 8 sequences concurrently with a window of 16 positions, the sequential order and temperature 0.1, and report the mean over runs. Throughput is the number of generated tokens divided by the wall-clock time of decoding.

\paragraph{Thresholds and fitted curves.}
The threshold $\gamma$ trades accuracy for speed, so each WeDLM model gives a curve rather than a point. A first sweep over $\gamma\in\{0.2,0.4,0.6,0.8,1.2,2.0\}$ locates the most accurate threshold of each model. Each curve then consists of seven thresholds between this threshold and $\gamma=2.0$, chosen separately for each model and benchmark so that the accuracies are about evenly spaced. We fit a logistic function of the logarithm of the throughput to the seven points by least squares (root-mean-square error of 1.2 to 2.8 accuracy points) and read the throughput at the accuracy of Qwen3-8B-Base from the fitted curve.

\begin{figure}[!htb]
  \centering
  \begin{minipage}[c]{0.52\textwidth}
    \includegraphics[width=\linewidth]{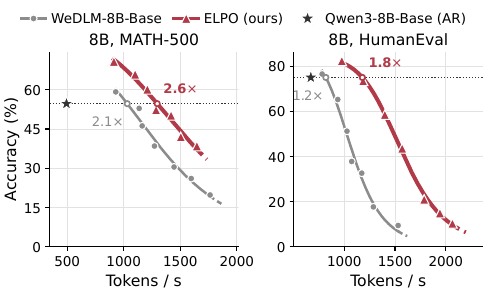}
  \end{minipage}\hfill
  \begin{minipage}[c]{0.45\textwidth}
  \caption{Accuracy and decoding throughput of WeDLM-8B-Base with and without ELPO, and of the autoregressive Qwen3-8B-Base (star), in the same inference engine with 8 concurrent sequences. Markers are measured thresholds, and lines are fitted logistic curves, dashed where they extend beyond the fastest measured point. The dotted line marks the accuracy of Qwen3-8B-Base, and the number at each crossing is the throughput of the curve at this accuracy relative to Qwen3-8B-Base.}
  \label{fig:tput_acc}
  \end{minipage}
\end{figure}

\paragraph{Results.}
\cref{fig:tput_acc} shows the curves. At the accuracy of Qwen3-8B-Base, ELPO generates 2.6$\times$ as many tokens per second on MATH-500 and 1.8$\times$ on HumanEval, compared with 2.1$\times$ and 1.2$\times$ for WeDLM-8B-Base without RL. The ELPO curve lies above the curve of the base model over the whole measured range. At equal throughput, it is more accurate, and at equal accuracy it is faster.

\section{Gradient Agreement with Step-by-Step Decoding}
\label{app:step_grad}
ELPO obtains the likelihood of all decoding steps of a rollout from one forward pass. This section verifies that the resulting gradient is the gradient of the decoding process itself, and measures how far the gradients of the baseline estimators are from it.

\begin{figure}[t]
  \centering
  \includegraphics[width=\textwidth]{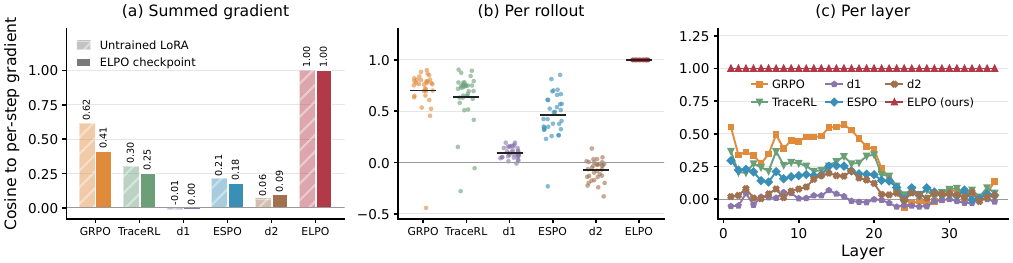}
  \caption{Cosine similarity between the gradient of each likelihood estimator and the step-by-step reference gradient on WeDLM-8B-Base math. (a) Gradient summed over 32 rollouts, at the untrained adapter and at the ELPO checkpoint. (b) Individual rollouts at the ELPO checkpoint, where the bar marks the mean. (c) Individual layers at the ELPO checkpoint.}
  \label{fig:step_grad}
\end{figure}


\begin{table}[t]
\centering
\caption{Agreement between the gradient of each likelihood estimator and the step-by-step reference gradient on WeDLM-8B-Base math (32 rollouts per weight setting). Cos (sum) is the cosine similarity of the gradients summed over the rollouts, Cos (mean) and Cos (min) are the mean and minimum of the per-rollout cosine similarity, and norm ratio and relative error are those of the summed gradient with respect to the reference. The norm ratio of ESPO is omitted because its sequence-level objective is normalized differently.}
\label{tab:step_grad}
\small
\begin{tabular}{llccccc}
\toprule
Weights & Estimator & Cos (sum) & Cos (mean) & Cos (min) & Norm ratio & Rel. error \\
\midrule
Untrained LoRA & ELPO (ours) & 1.0000 & 1.0000 & 1.0000 & 1.000 & $9.4\times10^{-4}$ \\
 & GRPO & 0.6158 & 0.5943 & 0.3224 & 1.171 & 0.96 \\
 & TraceRL & 0.3017 & 0.2402 & $-$0.3584 & 4.976 & 4.77 \\
 & d1 & $-$0.0116 & 0.0592 & $-$0.0995 & 6.864 & 6.95 \\
 & ESPO & 0.2108 & 0.1876 & 0.0165 & -- & 2.99 \\
 & d2 & 0.0650 & 0.0239 & $-$0.1069 & 7.974 & 7.97 \\
\midrule
ELPO checkpoint & ELPO (ours) & 1.0000 & 1.0000 & 1.0000 & 1.000 & $3.7\times10^{-5}$ \\
 & GRPO & 0.4086 & 0.7024 & $-$0.4426 & 0.142 & 0.95 \\
 & TraceRL & 0.2518 & 0.6384 & $-$0.2796 & 0.905 & 1.17 \\
 & d1 & 0.0005 & 0.0962 & $-$0.0100 & 0.402 & 1.08 \\
 & ESPO & 0.1783 & 0.4632 & $-$0.2325 & -- & 0.98 \\
 & d2 & 0.0950 & $-$0.0765 & $-$0.3308 & 0.377 & 1.03 \\
\bottomrule
\end{tabular}
\end{table}

\paragraph{Reference gradient.}
For a rollout with decoding steps $t=1,\dots,T$, we replay every step in a separate forward pass, whose input is the prompt, the tokens committed before step $t$, and mask tokens at the positions decoded in step $t$, exactly as the model sees them during decoding. The training loss of the tokens decoded in step $t$ is back-propagated through this forward pass, and the gradients of the $T$ steps are summed. This requires $T$ forward and backward passes per rollout (237 on average here) and serves as the reference.

\paragraph{Setup.}
We sample rollouts from WeDLM-8B-Base on the math training set with the training configuration of \cref{app:details} ($\gamma=0.8$, temperature 0.7, groups of 8) and keep the first 32 rollouts with a non-zero advantage, which contain about 18K response tokens and 7.6K decoding steps. For every estimator we compute the gradient of its training loss (clipped policy term and KL term) with respect to all 349M LoRA parameters in single precision, using the same rollouts and advantages, and compare it with the reference gradient. We repeat the comparison at two weight settings, each with its own rollouts, namely the untrained adapter and the ELPO checkpoint of \cref{tab:rl_main}. TraceRL merges every four decoding steps as in training, and d1 and ESPO use a single draw of their random masks.

\paragraph{Results.}
\cref{tab:step_grad} and \cref{fig:step_grad} report the agreement. The ELPO gradient coincides with the reference. The cosine similarity is 1.0000 for the summed gradient, for every single rollout and for every layer, and the relative error is $9.4\times10^{-4}$ at the untrained adapter and $3.7\times10^{-5}$ at the ELPO checkpoint, while the reference needs about 7.6K forward passes for the 32 rollouts and ELPO needs 32. The baseline estimators give different gradients. The cosine similarity of the summed gradient is 0.62 and 0.41 for GRPO, 0.30 and 0.25 for TraceRL, 0.21 and 0.18 for ESPO, 0.06 and 0.09 for d2, and close to zero for d1, and at the ELPO checkpoint individual rollouts reach negative values for every baseline. At the ELPO checkpoint, the per-layer cosine similarity of GRPO, TraceRL and ESPO lies between 0.13 and 0.57 in the first 20 layers and between $-0.06$ and 0.14 in the last 14 layers.

\section{Additional Analysis of Leap Tokens}
\label{app:leap_analysis}
\subsection{Low-ent.\ Leap at Matched TPF on MATH-500 and MBPP}
\begin{figure}[!htb]
    \centering
    \includegraphics[width=\textwidth]{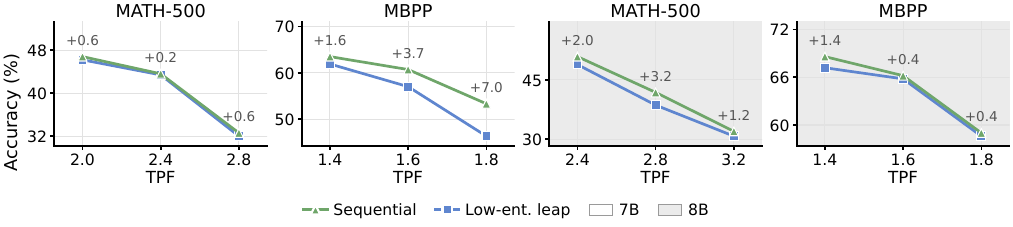}
    \caption{Accuracy of Low-ent.\ leap and the sequential order at matched TPF on MATH-500 and MBPP, in the format of \cref{fig:low_leap_tpf_acc}a.}
    \label{fig:low_leap_tpf_acc_appendix}
\end{figure}

\cref{fig:low_leap_tpf_acc_appendix} extends the comparison of \cref{fig:low_leap_tpf_acc}a to the two remaining benchmarks. The sequential order is again more accurate than Low-ent.\ leap at the same TPF in every setting.

\subsection{Case Study}
\label{app:case_study}
\cref{tab:case_study} shows two problems that the sequential order solves and a decoder with leaps fails. In both, the two outputs are identical up to a leap token, which is the first token at which they differ.

\paragraph{High-entropy leap.}
The function must sum the odd elements at even positions. After the shared prefix, the test for an odd element can be completed as \texttt{!= 0} or as \texttt{== 1}. The sequential order commits the operator first and then the value, and obtains \texttt{!= 0}. Under the arbitrary order no remaining position is below $\gamma$, so the decoder commits the position with the lowest entropy, which is the value \texttt{1}, while the operator on its left is still masked. The operator is filled afterwards as \texttt{!=}. Each of the two tokens belongs to a correct completion, but together they select the even elements.

\paragraph{Low-entropy leap.}
Both decoders derive $a=7$, $b=-2$ and $c=0$ correctly and write \texttt{a+b+c=7}. At the next step, the plus sign has an entropy above $\gamma$, while the digit \texttt{2} after it is below $\gamma$. The sequential order commits only the plus sign. With it in place, the prediction at the next position changes from \texttt{2} to \texttt{(-}, and the decoder writes \texttt{7+(-2)+0} and the answer 5. Low-ent.\ leap commits \texttt{2} at once. No position is left for the sign, so the sum becomes \texttt{7+2+0} and the answer 9.

\begin{table}[!htb]
\centering
\caption{Case study of a high-entropy and a low-entropy leap (greedy decoding, $\gamma=0.2$). [M] is a position that is still masked when the underlined leap token is committed, and the leap step lists the entropy of the prediction at each of these two positions at that step.}
\label{tab:case_study}
\small
\setlength{\tabcolsep}{5pt}
\begin{tabular}{@{}lp{0.72\textwidth}l@{}}
\toprule
\multicolumn{3}{@{}l}{\textit{High-entropy leap} (HumanEval/121, WeDLM-7B, arbitrary order)} \\
\quad Task          & Return the sum of all odd elements that are in even positions of a list. & \\
\quad Shared prefix & \texttt{return sum(x for i, x in enumerate(lst) if i \% 2 == 0 and x \% 2} & \\
\quad Leap step     & \texttt{x \% 2 [M] \underline{1}} \quad entropy 0.54 at \texttt{[M]} and 0.38 at \texttt{\underline{1}} & \\
\quad Sequential    & \texttt{... and x \% 2 != 0)} & correct \\
\quad Arbitrary     & \texttt{... and x \% 2 != 1)} & wrong \\
\midrule
\multicolumn{3}{@{}l}{\textit{Low-entropy leap} (MATH-500, WeDLM-7B, Low-ent.\ leap)} \\
\quad Task          & The graph of $f(x)=\frac{2x}{x^2-5x-14}$ has vertical asymptotes $x=a$ and $x=b$, and horizontal asymptote $y=c$. Find $a+b+c$. & \\
\quad Shared prefix & \texttt{... so \$x=7\$ and \$x=-2\$. ... so \$y=0\$. Therefore, \$a+b+c=7} & \\
\quad Leap step     & \texttt{a+b+c=7[M]\underline{2}} \quad entropy 0.99 at \texttt{[M]} and 0.18 at \texttt{\underline{2}} & \\
\quad Sequential    & \texttt{... \$a+b+c=7+(-2)+0=\textbackslash boxed\{5\}\$} & correct \\
\quad Low-ent.\ leap & \texttt{... \$a+b+c=7+2+0=\textbackslash boxed\{9\}\$} & wrong \\
\bottomrule
\end{tabular}
\end{table}

\subsection{RL in the Arbitrary Order}
\label{app:leap_rl}
\cref{sec:analysis} compares the two orders on the base models. RL with rollouts in the arbitrary order might teach the model to avoid the leaps that cost accuracy and thereby remove the advantage of the sequential order.

\paragraph{Setup.}
Since ELPO computes the exact likelihood of contiguous parallel decoding, we train with GRPO, whose autoregressive likelihood does not depend on the decoding order. The rollouts and the evaluations during training use the arbitrary order, and the remaining settings follow the GRPO baseline of \cref{app:details}. We evaluate with greedy decoding on MATH-500 and on the MBPP test split and select the checkpoint with the highest accuracy.

\begin{figure}[!htb]
  \centering
  \includegraphics[width=0.85\textwidth]{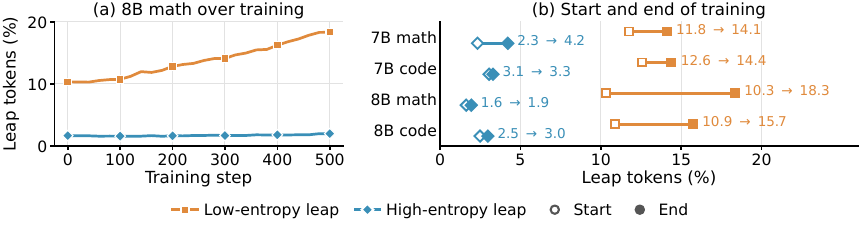}
  \caption{Share of response tokens committed as low-entropy and high-entropy leaps during RL in the arbitrary order. (a) Every evaluation of the WeDLM-8B math run. (b) The first and the last evaluation of all four runs.}
  \label{fig:arb_rl_leap}
\end{figure}

\begin{table}[!htb]
\centering
\caption{Accuracy (\%) and TPF of the base models and of the checkpoints after RL in the arbitrary order, each decoded in both orders. The more accurate order of each pair is in bold.}
\label{tab:arb_rl_order}
\small
\setlength{\tabcolsep}{4pt}
\begin{tabular}{@{}llcccccccc@{}}
\toprule
 & & \multicolumn{4}{c}{Base} & \multicolumn{4}{c}{RL in the arbitrary order} \\
\cmidrule(lr){3-6} \cmidrule(l){7-10}
 & & \multicolumn{2}{c}{Sequential} & \multicolumn{2}{c}{Arbitrary} & \multicolumn{2}{c}{Sequential} & \multicolumn{2}{c}{Arbitrary} \\
\cmidrule(lr){3-4} \cmidrule(lr){5-6} \cmidrule(lr){7-8} \cmidrule(l){9-10}
Model & Benchmark & Acc & TPF & Acc & TPF & Acc & TPF & Acc & TPF \\
\midrule
WeDLM-7B & MATH-500 & \textbf{35.6} & 2.30 & 28.8 & 2.30 & \textbf{37.8} & 2.43 & 37.6 & 2.44 \\
 & MBPP & \textbf{43.2} & 1.93 & 38.6 & 1.98 & \textbf{44.2} & 1.89 & 42.6 & 1.90 \\
\midrule
WeDLM-8B & MATH-500 & \textbf{45.8} & 2.83 & 45.6 & 2.86 & \textbf{49.0} & 3.03 & 46.6 & 3.03 \\
 & MBPP & \textbf{47.6} & 1.99 & 37.6 & 1.99 & \textbf{56.0} & 2.23 & 54.8 & 2.41 \\
\bottomrule
\end{tabular}
\end{table}

\paragraph{RL does not remove leap tokens.}
\cref{fig:arb_rl_leap} tracks the share of response tokens that are committed as leaps. On WeDLM-8B math, low-entropy leaps rise steadily from 10.3\% to 18.3\% over training, and they become more frequent in all four runs. High-entropy leaps stay below 4.5\% of the tokens and end higher than they start in every setting. RL in the arbitrary order thus does not teach the model to avoid leaps but makes it commit more tokens out of order.

\paragraph{The sequential order remains more accurate after RL.}
\cref{tab:arb_rl_order} decodes the base models and the selected checkpoints in both orders. The checkpoints were trained in the arbitrary order and selected by their accuracy in it, which favors the arbitrary order in this comparison. Decoding them in the sequential order is nevertheless 1.2 to 2.4 points more accurate in three settings and 0.2 points on WeDLM-7B math, at the same TPF up to 0.01 except on WeDLM-8B code, where it commits fewer tokens per pass. RL narrows the gap of the base models in three settings, most on WeDLM-8B code from 10.0 to 1.2 points, and widens it on WeDLM-8B math from 0.2 to 2.4 points. Training for the arbitrary order therefore does not make leaps harmless.


\end{document}